\documentclass{birkjour_t2}
\usepackage{amssymb,booktabs}
\usepackage[hidelinks]{hyperref}
\newtheorem{theorem}{Theorem}
\newtheorem{lemma}[theorem]{Lemma}
\newtheorem{proposition}[theorem]{Proposition}
\newtheorem{corollary}[theorem]{Corollary}
\newcommand{\tr}{\operatorname{tr}}
\newcommand{\R}{\mathbb R}
\newcommand{\re}{\operatorname{Re}}
\newcommand{\T}{\mathsf T}
\title[Gyroscopic Stabilization by Two Traces]{A Two-Trace Criterion for Gyroscopic Stabilization:\\ Orthogonal Compression and Uniform Decay Margins}
\author{Zeping Hao}
\date{}
\begin{document}
\begin{abstract}
Consider a linear mechanical system with positive definite stiffness and symmetric, possibly indefinite, damping. We prove that a real skew-symmetric velocity coupling renders the system exponentially stable if and only if the damping trace and the inverse-stiffness-weighted damping trace are both positive. The sufficiency proof compresses the system along two successive directions, preserving both positive traces, and lifts a stabilizer of the compressed system by a single rank-two coupling. The two trace differences determine the limiting real parts of the fast poles and the leading real parts of the slow poles. We also show that uniform positive decay margins pass to convergent data sequences with positive definite limiting stiffness. A five-dimensional example gives an exact decay certificate and shows why excluding real unstable poles or imposing a prescribed kernel does not suffice.
The compression can be iterated without assuming simple stiffness eigenvalues or imposing a bound on their spread. The analysis distinguishes a margin for a fixed stabilizer, a uniform margin for a convergent sequence, and the separate problem of optimizing that margin. A narrow-spectrum estimate gives an alternative sufficient condition for a simpler fixed-basis construction.
\end{abstract}
\maketitle

\section{Introduction}
Consider the mass-normalized system
\begin{equation}\label{eq:system}
 \ddot x+(D+G)\dot x+Kx=0,\qquad K=K^\T\succ0,\quad D=D^\T,\quad G=-G^\T.
\end{equation}
The design variable is $G$, with no prescribed norm or sparsity constraint. It does not directly dissipate energy: the derivative of $\frac12(\dot x^\T\dot x+x^\T Kx)$ is $-\dot x^\T D\dot x$. A skew coupling can nevertheless change the directions of motion and the pole locations. The associated quadratic eigenvalue problem is standard in vibration analysis \cite{tisseur}. Kliem and Pommer \cite{kliem} and Damm and Homeyer \cite{damm} studied stabilization with indefinite damping and identified two necessary trace inequalities. Chekhonadskikh \cite[p.~71]{chek} attributes the sufficiency proofs for dimensions three and four to Damm and Homeyer \cite{damm-pamm} and discusses pole-based design. The question has also been posed for diagonal stiffness with distinct entries.\footnote{S. Rawat, MathOverflow question 457206 (2023), \url{https://mathoverflow.net/questions/457206}.} We treat the existence problem for each fixed pair $(K,D)$, not optimal pole placement or the parameter-dependent stability problems studied by Kushel and Pavani \cite{kushel}.

Write $T=\tr D$, $S=\tr(K^{-1}D)$, and
\begin{equation}\label{eq:p} p_G(z)=\det(z^2 I+z(D+G)+K).\end{equation}
The zeros of $p_G$ are the eigenvalues of the first-order state matrix $\left(\begin{smallmatrix}0&I\\-K&-(D+G)\end{smallmatrix}\right)$, with multiplicity: the characteristic determinant reduces to \eqref{eq:p} by block elimination for $z\ne0$, and then by polynomial identity. We say that $p_G$ is Hurwitz if all its zeros have strictly negative real part.

\begin{theorem}\label{thm:main}
For every dimension $n\ge1$ and every real pair $K=K^\T\succ0$, $D=D^\T$, there exists a real skew-symmetric $G$ such that $p_G$ is Hurwitz if and only if $T>0$ and $S>0$.
\end{theorem}

\paragraph{Necessity.} The polynomial is monic of degree $2n$ and the coefficient of $z^{2n-1}$ is $\tr(D+G)=T$. Factoring out $K$ at $z=0$ shows that $p_G'(0)=\det(K)S$: the coefficient of $z$ in $\det(I+zM+z^2N)$ is $\tr M$, and $\tr(K^{-1}G)=0$ by transposition and the cyclic trace identity. For a real Hurwitz polynomial, the real linear and conjugate-pair quadratic factors have strictly positive coefficients. Thus $T>0$ and $\det(K)S>0$.

\section{Compression with two positive traces}
For a subspace $V$ with orthonormal basis matrix $U$, write $K_V=U^\T KU$ and $D_V=U^\T DU$. Their traces of interest are $T_V=\tr D_V$ and $S_V=\tr(K_V^{-1}D_V)$. Compression is not assumed to decouple the original dynamics. Put $A=K^{-1}$. For a nonzero $x$, write $[x]$ for its unoriented line and let $V=x^\perp$. Define
\begin{equation}\label{eq:quot} f([x])=\frac{x^\T Dx}{x^\T x},\qquad h([x])=\frac{x^\T ADAx}{x^\T Ax}.\end{equation}
Then $T-T_V=f([x])$ and $S-S_V=h([x])$. Indeed, in an orthonormal basis starting with $x/\|x\|$, write $A=\left(\begin{smallmatrix}a&b^\T\\b&C\end{smallmatrix}\right)$. The block inverse formula gives $K_V^{-1}=C-bb^\T/a$, so
\begin{equation}\label{eq:schur} A-\frac{Ax x^\T A}{x^\T Ax}=0\oplus K_V^{-1}.\end{equation}
Taking the trace after multiplication by $D$ proves the second identity. In particular one must invert the compressed stiffness anew at each compression.

\begin{lemma}[Rayleigh bands]\label{lem:band}
For a real symmetric matrix in dimension $n\ge3$, the unoriented directions on which its Rayleigh quotient lies in a given open interval form a path-connected set whenever nonempty. The interval may be unbounded.
\end{lemma}
\begin{proof}
In an orthonormal eigenbasis, a unit vector has entries $\sigma_i\sqrt{p_i}$ with $\sigma_i\in\{-1,1\}$, $p_i\ge0$, and $\sum_i p_i=1$. The quotient is $\sum_i\mu_i p_i$, where $\mu_i$ are the eigenvalues. The allowed weights form a convex set, so for fixed signs we can interpolate between weights. If an allowed weight has $p_i=0$, one can travel to that face, change the sign at coordinate $i$ there, and return. At most one coordinate face is unavailable: if some $\mu_i$ is inside the interval, the corresponding vertex lies on every other face. Otherwise there must be eigenvalues on both sides of the interval (including its endpoints), and removing one coordinate can destroy feasibility only if it was the sole coordinate on its side. Both sides cannot each be singletons when $n\ge3$. In the case of a single unavailable face, choose the overall signs of the endpoint representatives so that their signs agree at that coordinate; overall sign does not change a line. Flip all other required signs and interpolate. This constructs the path.
\end{proof}

\begin{lemma}[A simultaneous one-line split]\label{lem:line}
If $n\ge3$ and $T,S>0$, there is a direction with $0<f<T$ and $0<h<S$.
\end{lemma}
\begin{proof}
The quotient $h$ is the Rayleigh quotient of $A^{1/2}DA^{1/2}$ in the direction $[A^{1/2}x]$. Its matrix has trace $S$. Both bands are nonempty, because a Rayleigh quotient attains the average eigenvalue, here $T/n$ or $S/n$, and both bands are path-connected by Lemma~\ref{lem:band}. It is enough to find a witness for each of the four intersections obtained by pairing either $f>0$ or $f<T$ with either $h>0$ or $h<S$. Indeed, if the bands were disjoint, the entire $h$ band would lie in $f\le0$ or in $f\ge T$. The opposite strict half-level set of $f$ would then be disjoint from the $h$ band and, by its path connectivity, would miss either $h>0$ or $h<S$. This would contradict one of the witnesses.

Choose an orthonormal eigenbasis of $A$, and put $Ae_i=a_i e_i$ and $d_i=e_i^\T De_i$. If some $d_i$ are positive and some negative, a positive and a negative coordinate give the two same-side witnesses, respectively. For $f>0$, $h<S$, take $i$ with smallest $a_i$ among positive coordinates and $j$ with largest $a_j$ among negative coordinates. Write $u=a_i$, $v=a_j$, $p=d_i>0$, and $b=-d_j>0$. On $x=\sqrt{q}e_i+\sqrt{1-q}e_j$, the condition $f=0$ occurs at an interior point approachable from $f>0$: with $r=\sqrt{q/(1-q)}$, the sign of $f$ is that of $pr^2+2D_{ij}r-b$, which has exactly one positive, simple zero. At this zero, eliminating the cross term gives
\begin{equation}h=(u-v)\frac{upq+vb(1-q)}{uq+v(1-q)}.\end{equation}
If $u\le v$ then $h\le0<S$. Otherwise put $P=\sum_{d_k>0}d_k$ and $B=\sum_{d_k<0}(-d_k)$. Since $P>B$, we have
\[ S\ge uP-vB=(u-v)P+vT>(u-v)\max(p,b)\ge h.\]
A small move to the positive side preserves $h<S$. Applying the same argument to $(A^{-1},A^{1/2}DA^{1/2})$ with direction $[A^{1/2}x]$ exchanges $f,h$ and $T,S$; it gives the other mixed witness.

If all $d_i\ge0$ and at least two are positive, any positive coordinate lies in both bands. If exactly one is positive, start at a zero diagonal coordinate and move slightly toward the positive coordinate, choosing the sign that makes the cross term nonnegative. Both numerators are then positive, since the cross term has the same sign in the two numerators, and both quotients tend to zero as the displacement tends to zero. The two upper bounds follow for small displacements.
\end{proof}

\begin{corollary}[Codimension-two compression]\label{cor:split}
If $n\ge4$ and $T,S>0$, there exists a subspace $W$ of dimension $n-2$ with $0<T_W<T$ and $0<S_W<S$.
\end{corollary}
\begin{proof}
Apply Lemma~\ref{lem:line} once in the original space and once in the resulting $(n-1)$-dimensional compressed space. Stiffness stays positive definite. Equation~\eqref{eq:schur} gives strict positive decreases and strict positive remainders at both steps. Successive orthogonal compressions onto nested subspaces agree with direct compression onto the smallest one.
\end{proof}

\section{Lifting a stabilizer by a rank-two coupling}
\begin{lemma}\label{lem:lift}
Let $n\ge2$ and let $W$ have codimension two. If a skew $G_W$ makes the compressed polynomial $p_W$ Hurwitz, and $T_W<T$, $S_W<S$, then a skew $G$ makes the full polynomial Hurwitz. For $W=\{0\}$ take $p_W=1$, $T_W=S_W=0$ and $\det K_W=1$.
\end{lemma}
\begin{proof}
Use orthonormal coordinates ordered as $W^\perp\oplus W$. Extend $G_W$ by zero and add $tJ$ on $W^\perp$, where $t>0$ and $J=\left(\begin{smallmatrix}0&1\\-1&0\end{smallmatrix}\right)$. Only two entries depend on $t$. Expanding in those entries yields
\begin{equation}\label{eq:detlift}
 p_t(z)=p_0(z)+tz c(z)+t^2z^2p_W(z),\qquad c(0)=0,\quad \deg c\le2n-3.
\end{equation}
The coefficient of $(tz)^2$ is the complementary principal determinant: its product sign cancels the sign of the transposition of the two selected indices. The linear coefficient $c$ is a difference of two off-diagonal cofactors, equal at $z=0$ by symmetry of $K$. In each off-diagonal cofactor at most $n-2$ factors can come from quadratic diagonal entries; the remaining factor has degree at most one. This proves the degree bound. Set $a=\det K>0$, $b=\det K_W>0$. As in the necessity argument, $p_0(0)=a$, $p_0'(0)=aS$, $p_W(0)=b$, and $p_W'(0)=bS_W$.

We use the following polynomial form of Rouch\'e's theorem. If a polynomial $Q$ differs from $P$ by less than $|P|$ on a circle, their root counts in the disk coincide, counting multiplicities. To see this for polynomials, factor $P$ and $Q$: each linear factor contributes one winding of its value around zero exactly when its root lies in the disk. On the boundary $Q/P$ has values in $\{w:|w-1|<1\}$, and thus has zero winding. This is the same argument-counting idea as in the Nyquist criterion. Consequently uniform convergence on a circle on which the limit does not vanish preserves its interior root count. Every convergence below is uniform on fixed bounded sets, by the polynomial formulas.

\paragraph{Slow roots.} Put $\varepsilon=1/t$ and $z=\varepsilon\zeta$. Then
\[p_t(\varepsilon\zeta)=a+b\zeta^2+\varepsilon L_\varepsilon(\zeta),\quad
 L_\varepsilon(\zeta)\longrightarrow aS\zeta+c'(0)\zeta^2+bS_W\zeta^3.\]
In a small disk around either simple root $\zeta_0=\pm i\sqrt{a/b}$ of the limit, there is exactly one root $\zeta_\varepsilon$, converging to $\zeta_0$. Subtract the limiting equation from the exact equation and divide by $b(\zeta_\varepsilon+\zeta_0)$ to obtain
\[\frac{\zeta_\varepsilon-\zeta_0}{\varepsilon}
 =-\frac{L_\varepsilon(\zeta_\varepsilon)}{b(\zeta_\varepsilon+\zeta_0)}
 \longrightarrow -\frac{a(S-S_W)+c'(0)\zeta_0}{2b}.\]
The term $c'(0)\zeta_0$ is purely imaginary. Thus $t^2\re z\to-a(S-S_W)/(2b)<0$ for these two roots.

\paragraph{Bounded roots.} For fixed $z$, $t^{-2}p_t(z)\to z^2p_W(z)$. Choose disjoint closed disks in the open left half-plane around the distinct roots of $p_W$. They contain a total of $2n-4$ roots of $p_t$ for all sufficiently large $t$. Shrinking the disks shows their sum converges to the sum of the roots of $p_W$, which is $-T_W$.

\paragraph{Fast roots.} For $z=t\zeta$, $t^{-2n}p_t(t\zeta)\to\zeta^{2n-2}(\zeta^2+1)$, where the term linear in $t$ vanishes by the degree bound. There is one root in each of two small conjugate disks around $\pm i$ in the scaled variable. In the original variable their moduli diverge and the two roots are conjugates. The three groups are eventually disjoint and their counts sum to $2n$. The sum of all roots is $-T$ and the slow roots have sum tending to zero, so each fast root has real part tending to $-(T-T_W)/2<0$. Hence for sufficiently large finite $t$ every root is in the open left half-plane. An orthogonal change back to the original coordinates preserves skew symmetry and the characteristic determinant.
\end{proof}

\section{Low-dimensional bases and proof of sufficiency}
In dimension one the damping and stiffness coefficients are both positive, so the scalar quadratic is Hurwitz. In dimension two apply Lemma~\ref{lem:lift} with $W=\{0\}$. In dimension three, if $D\succ0$ take $G=0$: for a singular pencil at $z$ choose a nonzero complex null vector $v$ and multiply on the left by $v^*$. This gives a scalar quadratic in $z$ with positive real coefficients $v^*v$, $v^*Dv$, $v^*Kv$. Its roots have negative real part. Otherwise the Rayleigh quotient of $D$ attains both a nonpositive value and a positive value, the latter because $T>0$. Choose a unit $w$ with $0<w^\T Dw<\min(T,\lambda_{\min}(K)S)$. For $W=\R w$, we have $0<T_W<T$ and $0<S_W=T_W/(w^\T K w)<S$. The one-dimensional compression is Hurwitz, and Lemma~\ref{lem:lift} applies.

For $n\ge4$ use strong induction: Corollary~\ref{cor:split} supplies $W$, the induction hypothesis stabilizes its compression, and Lemma~\ref{lem:lift} gives the desired $G$. This finishes Theorem~\ref{thm:main}. In particular, when $K=\operatorname{diag}(k_i)$, $S=\sum_iD_{ii}/k_i$. The theorem then answers the diagonal-stiffness existence question without requiring distinct $k_i$ or excluding singular indefinite $D$.

\section{Uniform margins and limits}\label{sec:margin}
For a fixed stabilizer, define its decay margin as $-\max\{\re z:p_G(z)=0\}$. This is a spectral margin, not a bound on transient amplification. A fixed stabilizer with positive margin retains at least half of that margin for all sufficiently close pairs $(K,D)$. To see this, place small disks around its distinct poles inside the half-plane with that half-margin and use the root counts above; the degree stays fixed and all poles are counted. Thus the same $G$ works along any sufficiently close approximation sequence, including approximations by positive definite simple-spectrum stiffness. Also, on a compact family of admissible pairs in a fixed dimension, finitely many such neighborhoods give a common positive margin with a choice from finitely many stabilizers. Neither assertion says that one stabilizer works on the whole compact family. For an explicit nonconstant sequence at a fixed stable triple, take $c_j=1+1/j$ and $(K_j,D_j,G_j)=(c_j^2K,c_jD,c_jG)$. The poles are exactly the original poles multiplied by $c_j$, so the original margin works on the entire sequence.

\begin{proposition}\label{prop:limit}
Let $(K_j,D_j)\to(K,D)$ in fixed dimension $n\ge1$ with positive definite stiffnesses, positive definite limiting stiffness, and symmetric damping. If $G_j=-G_j^\T$ gives every root a real part at most $-\eta$ for one fixed $\eta>0$, then some real skew $G$ gives the limiting system the same margin.
\end{proposition}
\begin{proof}
Each root has modulus at least $\eta$. The product of all $2n$ root moduli equals $\det K_j$, bounded above by $M$. Hence each modulus is at most $R=M/\eta^{2n-1}$. By Vi\`ete's formulas the $z^{2n-2}$ coefficient has modulus at most $\binom{2n}{2}R^2$. From the determinant expansion the same coefficient is
\begin{equation}\label{eq:coercive}
\tr K_j+\frac12\bigl[(\tr D_j)^2-\tr(D_j^2)+\|G_j\|_F^2\bigr].
\end{equation}
Indeed it is $\tr K_j$ plus the sum of the two-by-two principal minors of $D_j+G_j$; the mixed trace is zero and $\tr(G_j^2)=-\|G_j\|_F^2$. Thus $G_j$ is bounded and has a convergent subsequence with a skew limit $G$. The polynomials converge coefficientwise along it. A root strictly to the right of $-\eta$ in the limit would give a small disk there containing roots of the approximants, a contradiction. The estimate explicitly requires a positive uniform margin, not merely strict stability at each index.
\end{proof}

The positivity of the uniform margin is essential. For example, take $K_j=I$, $D_j=j^{-1}I$, and $G_j=0$. Every approximating system is Hurwitz, but the limiting pair has $T=0$ and cannot be stabilized by any skew coupling, by Theorem~\ref{thm:main}. More generally, Vi\`ete's formula bounds any attainable decay margin by $T/(2n)$, so no data-independent positive margin is available over the full admissible set.

\section{Five-dimensional certificates and restrictions}
\subsection{No real poles does not imply stability}
Take
\[K=\operatorname{diag}(1,2,3,4,5),\qquad D=\operatorname{diag}(1/2,-1/10,-1/10,-1/10,-1/10).\]
Then $(T,S)=(1/10,223/600)$. For real $z$, each diagonal entry of $z^2I+zD+K$ is positive (its discriminant is negative). Adding the real skew matrix $zG$ cannot make it singular: a real null vector would contradict positivity of the quadratic form. However, for every $G$ with $Ge_1=0$, the complementary four-dimensional block has damping trace $-2/5$. Its eight poles sum to $2/5$, so at least one has real part at least $1/20$. This failure is independent of the coupling strength in that block.

Allowing the first coordinate to couple resolves the obstruction. Take the strict upper-triangular entries $G_{14}=2$, $G_{15}=24/5$, $G_{24}=-3/2$, $G_{25}=32/5$, $G_{34}=7/4$, with all others zero. Table~\ref{tab:coeff} records the characteristic polynomial. For $q(z)=p_G(z-1/1000)$ the first column of the Routh array has eleven positive entries (Appendix~\ref{app:exact}), so this specific $G$ has decay margin greater than $1/1000$. The example is a certificate for a single pair, not evidence used in the existence proof.
\begin{table}[ht]
\centering
\caption{Exact coefficients $[z^k]p_G(z)$ for the coupled example.}\label{tab:coeff}
\begin{tabular}{@{}rlrl@{}}\toprule
$k$ & Coefficient & $k$ & Coefficient \\ \midrule
0 & $120$ & 6 & $51832591/40000$ \\
1 & $223/5$ & 7 & $32783/4000$ \\
2 & $299173/200$ & 8 & $35269/400$ \\
3 & $35323/160$ & 9 & $1/10$ \\
4 & $65546081/20000$ & 10 & $1$ \\
5 & $41958749/400000$ & & \\ \bottomrule
\end{tabular}
\end{table}

\subsection{Positive traces do not guarantee a coordinate-plane split}
For $K=\operatorname{diag}(1,2,3,4,5)$ and $D=\operatorname{diag}(5,-1,-1,-1,-1)$, the two total traces are $1$ and $223/60$. Every coordinate two-plane has damping trace $4$ or $-2$, so none satisfies the compression criterion $0<T-T_W<T$. This explains why the arbitrary directions in Lemma~\ref{lem:line} are needed, even with diagonal input data. More restrictive five-dimensional results for prescribed signs of the damping diagonal, or five- and six-dimensional results with two stiffness eigenvalues, follow directly from Theorem~\ref{thm:main}; they are not additional hypotheses of the theorem.

Even a search over planes spanned by one eigenvector of $K$ and a mixture of two other eigenvectors can be too restrictive if it requires their two diagonal damping values to strictly bracket a prescribed target. For example, with $K=\operatorname{diag}(1,2,3,4,5)$ and $D=I+2(e_1e_2^\T+e_2e_1^\T)$, the two traces are $5$ and $137/60$, but every diagonal damping entry equals $1$, so no strict bracket is possible. Nevertheless, $G=2(e_1e_2^\T-e_2e_1^\T)$ makes $D+G$ upper triangular. The polynomial then factors as $\prod_{i=1}^5(z^2+z+i)$, with every root having real part $-1/2$. This example distinguishes failure of the strict search filter from failure of stabilization.

A different restriction illustrates a failure even when both kernel and complementary traces are positive. Set $R=\operatorname{diag}(2,1,101/100,102/100)$, $B=40e_1e_1^\T-9I_4$, and use the five-dimensional matrices
\[L=\begin{pmatrix}R&e_1\\0&1\end{pmatrix},\quad K=(L^\T L)^{-1},\quad D=\begin{pmatrix}B&d e_1\\d e_1^\T&\epsilon\end{pmatrix},\qquad d=-(93+\epsilon)/4,\quad \epsilon>0.\]
The stiffness is positive definite with distinct eigenvalues: $L^\T L$ has three distinct diagonal eigenvalues $1,(101/100)^2,(102/100)^2$, and two from the block $\left(\begin{smallmatrix}4&2\\2&2\end{smallmatrix}\right)$, which do not coincide with the other three. The fixed kernel $e_5$ transforms to $L^{-\T}e_5=e_5$. The two compressed damping matrices, before and after transforming by $L$, are $B$ and $C=\operatorname{diag}(31,-9,-9(101/100)^2,-9(102/100)^2)\preceq B$, both with positive trace; the corresponding kernel contributions are both $\epsilon$. A rank-four skew coupling with this kernel acts as $H$ and $H'=RHR^\T$ on the two complements. If both orthogonal rotation planes of $H$ have nonnegative compressed damping trace, each receives a squared projection of $e_1$ between $9/20$ and $11/20$: on a plane with projection weight $w$ the trace of $B$ is $40w-18$. Therefore $u(H)=\|He_1\|^2/\sum_{i<j}H_{ij}^2$ lies in the same interval, being the weighted average of the two projection weights with squared angular frequencies as weights. If both rotation planes of $H'$ have nonnegative trace for $C$, then by $C\preceq B$ we likewise need $u(H')\le11/20$. But coefficients involving coordinate one are magnified in squared magnitude by at least $4$, whereas all others grow by at most $M_0=[(101/100)(102/100)]^2$. Hence
\[u(H')\ge\frac{4u(H)}{4u(H)+M_0(1-u(H))}\ge\frac{4(9/20)}{4(9/20)+M_0(11/20)}>\frac{11}{20}.\]
Thus this particular simultaneous-plane test can fail. It neither refutes Theorem~\ref{thm:main} nor rules out every stabilizer with the chosen kernel in this second example.

\section{Conclusion}
The trace conditions are both necessary and sufficient for unrestricted skew velocity coupling. The proof separates the geometric task of choosing a compression from the spectral task of lifting its stabilizer. It also distinguishes a positive spectral margin for fixed data, a common margin on nearby data, and constraints such as prescribed kernels or bounded coupling strength. The construction does not optimize the margin or give an optimal bound on the required coupling norm.

\appendix
\section{A fixed-basis alternative for narrow stiffness spectra}\label{app:narrow}
The unrestricted existence theorem does not itself prescribe a basis. A simpler basis selection can be used under a quantitative spectral-width restriction. Let $a=T/n>0$, $k=(\lambda_{\max}(K)+\lambda_{\min}(K))/2$, and $b=(\lambda_{\max}(K)/\lambda_{\min}(K)-1)/2$. Select an orthonormal basis with every diagonal entry of $D$ equal to $a$: choose the first direction by the Rayleigh-quotient interval, then repeat on its orthogonal complement, whose average trace is still $a$. Remove two basis vectors at a time. In any remaining $m$-dimensional subspace $V$, set $s_V=\tr(K_V^{-1}D_V)$. Since $\|kK_V^{-1}-I\|_2\le b$, we have $|ks_V-ma|\le mb\|D\|_2$. Therefore $(n-1)b\|D\|_2<a$ guarantees positive weighted trace differences at each two-dimensional removal. Ordinary trace differences are $2a$. Start at dimension zero or one and use Lemma~\ref{lem:lift} in reverse order.

A bound without an explicit dimension factor follows by estimating the removed two-dimensional block directly. In coordinates $V=P\oplus W$ write $K_V=\left(\begin{smallmatrix}A_0&B_0^\T\\B_0&C_0\end{smallmatrix}\right)$, let $H=C_0^{-1}B_0$, $Q=A_0-B_0^\T H$, $L_0=\binom{I}{-H}$, and $U=\binom{I}{0}$. Block inversion gives $K_V^{-1}-(0\oplus C_0^{-1})=L_0Q^{-1}L_0^\T$. Since $\|K_V-kI\|_2\le k-\lambda_{\min}(K)$, we have $\|H\|_2\le b$; also $Q^{-1}=U^\T K_V^{-1}U$, so $\|kQ^{-1}-I\|_2\le b$. Expanding $L_0=U+(L_0-U)$ gives
\[\|L_0^\T D_V L_0-U^\T D_V U\|_2\le(2b+b^2)\|D\|_2.\]
Taking traces of two-by-two products, using $|\tr(XY)|\le2\|X\|_2\|Y\|_2$ and $\tr(U^\T D_V U)=2a$, yields
\[|k(s_V-s_W)-2a|\le 2[b+(1+b)(2b+b^2)]\|D\|_2.\]
For $W=\{0\}$ use $H=0$, $L_0=U$, and $Q=K_V$. Thus $[b+(1+b)(2b+b^2)]\|D\|_2<a$ also guarantees the lift at every step. Unlike the first bound, this condition does not explicitly scale with dimension; it is not claimed to dominate the first bound in all regimes.

For instance, let $n=10$, let $D$ have six eigenvalues $1$ and four eigenvalues $-1$, and let $K$ have its eigenvalues in $[1,11/10]$ with both endpoints attained. Then $a=1/5$ and $b=1/20$. The dimension-independent left-hand side is $1261/8000<1/5$, whereas the first bound's left-hand side is $9/20>1/5$. This comparison needs no alignment of eigenvectors.

\section{Reproducing the rational certificate}\label{app:exact}
The accompanying \texttt{verify\_example.py} uses only Python's standard library. It expands the determinant by permutations with exact rational arithmetic, checks Table~\ref{tab:coeff}, and shifts the polynomial using the binomial formula. For the Routh array with adjacent rows $a,b$ (older and newer), the next row has entries $(b_0 a_{i+1}-a_0 b_{i+1})/b_0$, padding omitted coefficients by zero. The first two rows are the even- and odd-indexed coefficient lists in descending degree order. No first-column pivot vanishes. The script also verifies independently that the ten leading Hurwitz determinants of the shifted polynomial are positive, by rational elimination. Both checks require no root rounding or optimization software.

\section*{Statements and Declarations}
\paragraph{Data and code availability.} No external data were used. The exact verification script accompanies the manuscript.
\paragraph{Generative AI use.} Hermes Agent with OpenAI Codex was used to assist in developing and checking proof arguments, assembling the manuscript from prior notes, and preparing the reproducibility code.


\begin{thebibliography}{9}
\bibitem{tisseur} F. Tisseur and K. Meerbergen, The quadratic eigenvalue problem, \emph{SIAM Review} 43 (2001), 235--286. \url{https://doi.org/10.1137/S0036144500381988}.
\bibitem{kliem} W. Kliem and C. Pommer, Indefinite damping in mechanical systems and gyroscopic stabilization, \emph{Z. Angew. Math. Phys.} 60 (2009), 785--795. \url{https://doi.org/10.1007/s00033-007-7072-0}.
\bibitem{damm} T. Damm and J. Homeyer, On indefinite damping and gyroscopic stabilization, \emph{IFAC Proceedings Volumes} 44 (2011), 7589--7593. \url{https://doi.org/10.3182/20110828-6-IT-1002.01773}.
\bibitem{chek} A. V. Chekhonadskikh, Optimal gyroscopic stabilization of vibrational system: algebraic approach, \emph{Siberian Electronic Mathematical Reports} 21 (2024), 70--80. \url{https://doi.org/10.33048/semi.2024.21.006}.
\bibitem{damm-pamm} T. Damm and J. Homeyer, Gyroscopic stabilization of 2nd-order-systems with indefinite damping, \emph{PAMM} 11 (2011), 811--812. \url{https://doi.org/10.1002/pamm.201110394}.
\bibitem{kushel} O. Y. Kushel and R. Pavani, Novel versions of $D$-stability in matrices provide new insights into ODE dynamics, \emph{Mediterr. J. Math.} 20, article 225 (2023). \url{https://doi.org/10.1007/s00009-023-02434-x}.

\end{thebibliography}
\end{document}